%% file: main.tex
\documentclass[11pt,letterpaper]{article}
\usepackage[T1]{fontenc}
\usepackage{lmodern}
\usepackage[letterpaper,textwidth=6.65in,textheight=9.05in,headheight=14pt,headsep=17pt,footskip=28pt]{geometry}
\usepackage{amsmath,amssymb,mathtools,amsthm}
\usepackage{microtype,graphicx,booktabs}
\usepackage[font=small,labelfont=bf]{caption}
\usepackage[round,authoryear]{natbib}
\usepackage{xcolor,fancyhdr}
\definecolor{ink}{HTML}{183B50}
\definecolor{link}{HTML}{105C69}
\usepackage[hyperfootnotes=false,colorlinks=true,linkcolor=link,citecolor=link,urlcolor=link]{hyperref}
\hypersetup{
  pdftitle={When Is Rank One Worst for Randomized Gradient Clipping?},
  pdfauthor={Ruochong Zhang},
  pdfsubject={Privacy accounting for randomized gradient clipping},
  pdfkeywords={Differential privacy, randomized clipping, majorization, private optimization, trace estimation}
}
\newtheorem{theorem}{Theorem}[section]
\newtheorem{lemma}[theorem]{Lemma}
\newtheorem{proposition}[theorem]{Proposition}
\newtheorem{corollary}[theorem]{Corollary}
\newcommand{\E}{\mathbb E}
\newcommand{\R}{\mathbb R}
\newcommand{\N}{\mathcal N}
\newcommand{\op}{\mathrm{op}}
\newcommand{\tr}{\operatorname{tr}}
\newcommand{\eps}{\varepsilon}
\newcommand{\D}[3]{D_{#1}(#2\Vert #3)}

\begin{document}
\thispagestyle{plain}
\begin{center}
{\LARGE\bfseries\color{ink}When Is Rank One Worst for\\[3pt]Randomized Gradient Clipping?\par}
\medskip
{\large\bfseries Ruochong Zhang\par}
Fudan University, Shanghai, China\\
\href{mailto:22110180055@m.fudan.edu.cn}{\texttt{22110180055@m.fudan.edu.cn}}\par
\medskip
{\small December 15, 2026\par}
\end{center}
\begin{abstract}
\input{abstract}
\end{abstract}
\input{introduction}
\input{order}
\input{accounting}
\input{experiments}
\input{discussion}
\begingroup
\small
\bibliographystyle{plainnat}
\bibliography{references}
\endgroup
\clearpage
\appendix
\input{proofs}
\input{numerics}
\clearpage
\input{replication}
\end{document}

%% file: abstract.tex
We prove that a rank-one gradient spectrum simultaneously maximizes all tagged Gaussian privacy tests for randomized clipping in an explicit noise regime.
The test changes curvature as the squared norm estimate varies, so convex order alone cannot identify the worst spectrum.
By bounding the mean curvature under a tilted Gamma law, we establish the full majorization order for $k>4$ Gaussian probes and noise multiplier $\sigma$ satisfying $1/(12\sigma^2)\le 1-4/k$.
In dimension at least three, a necessary bound for this order matches through first order in $1/k$.
For Gaussian Hutch++, a residual spectral bound reduces the calibrated multiplier by a median of 6.07\% across 27 settings relative to a previous envelope and by 0.23\% relative to a plain sketch with matched leading matrix products.
At one fixed setting, changing only the noise scale improves BBC News accuracy by 0.505 percentage points across twelve paired training seeds.

%% file: introduction.tex
\section{Introduction}
Differentially private stochastic gradient descent (DP-SGD) clips a record's gradient before adding Gaussian noise. When a sketch estimates the norm, an underestimate lets the record move the sum farther than the intended clipping radius. The accountant must cover that possibility for every gradient the optimizer might encounter. How much noise does uncertainty about the gradient actually cost?

For a matrix gradient and $k$ Gaussian probes, the ratio of estimated to true squared norm has a particularly simple law. It is a weighted average of independent copies of $V_k=\chi_k^2/k$. The weights are the normalized squared singular values of the gradient. A rank-one gradient uses one copy. A gradient with $r$ equal nonzero singular values uses $V_{rk}$. The first distribution puts more mass in \emph{both} tails. The lower tail is dangerous for privacy, while the upper tail reduces the influence of a record.

This distinction affects how one takes a worst case. A bound on the probability of underestimation at every cutoff can charge for the lower tail of the first spectrum while denying credit for its upper tail. An example is the comparison variable $\min(V_k,1)$ used for Gaussian Hutch++ \citep{rc}. The actual Gaussian privacy test integrates over both tails. We ask whether a single spectrum can maximize that integral at \emph{every} likelihood-ratio threshold. Such a spectrum would give one scalar comparison for adaptive private updates.

There is a tempting argument for rank one. Averaging independent copies reduces variability in convex order. Unfortunately, the privacy test as a function of the squared norm ratio is concave precisely where the ratio is small. At sufficiently low noise, even two equal weights yield a larger test than one. The main difficulty is to decide when integration reverses this local curvature.

We show that a quantitative answer is possible. Write $\sigma$ for the noise standard deviation in units of the clipping radius and $\tau=1/(12\sigma^2)$. For $k>4$ and $\tau\le 1-4/k$, every transfer that makes the spectrum more concentrated increases the test weakly at every threshold. Conversely, in dimension at least three, the full ordering requires $\tau\le 1-4/k+O(k^{-2})$. The converse concerns all pairwise comparisons. Determining the exact cutoff for rank one alone remains open.

\paragraph{Contributions.}
\begin{itemize}
\item We prove a first-order sharp noise condition for spectral majorization of the tagged Gaussian tests.
\item We convert a bound on the largest residual eigenvalue into a two-component accountant for Gaussian Hutch++.
\item We separate the effects of the two accounting steps in noise calibration and paired subspace fine-tuning.
\end{itemize}

The choice of comparator matters. For one fixed Hutch++ setup, the three bounds give noise multipliers of $4.27335$, $4.13896$ and $4.01153$. A plain Gaussian sketch at a comparable matrix product count already gives $4.02646$. Accounting more precisely for a fixed routine saves noise. Choosing between routines also requires measuring orthogonalization costs and clipping accuracy.

\section{From a matrix gradient to a privacy test}
\label{sec:test}
\paragraph{Mechanism.}
Consider add/remove adjacency. At a common released history, a record has a fixed matrix gradient $M$ of norm $G=\|M\|_F$. A randomized estimator returns $\widehat G^2=G^2Y$. For $G>0$ assume $Y>0$ almost surely. If included, the record contributes $M\min(1,C/\widehat G)$ to the sum, with clipping radius $C>0$. A zero gradient contributes zero. The mechanism adds independent isotropic Gaussian noise of standard deviation $\sigma C$ and divides by a fixed public denominator. Parameters and the per-record clipping rule are common to the two datasets at this history.

Each record is selected independently with probability $q$. We require a common joint law for the other contributions and a hypothetical fresh sketch of the distinguished record on both sides. Its inclusion bit is independent of these variables and the noise. In particular, omitting the record reproduces the absent mechanism. These conditions can fail for batch-dependent gradients, normalization by the realized count, or hidden state with different conditional laws. Only noisy outputs and their postprocessings are released.

\paragraph{Gaussian sketch.}
For $G>0$, put $O=M^\top M/G^2$. Its eigenvalues $w_i$ are nonnegative and sum to one. For an independent standard Gaussian matrix $Z$ with $k$ columns,
\begin{equation}\label{eq:sketch}
 Y=\frac{\|MZ\|_F^2}{kG^2}
   \ \stackrel{d}{=}\ \sum_i w_i X_i,\qquad
 X_i\overset{\rm iid}{\sim} V_k .
\end{equation}
Rotating each probe into the eigenbasis proves the identity. This is the Gaussian version of stochastic trace estimation \citep{hutch,gausstrace}. The distributional identity relies on Gaussian probes.

\paragraph{Tagged comparison.}
For probability laws $A,B$, the hockey-stick divergence is
$\D{\lambda}{A}{B}=\int(dA-\lambda\,dB)_+$.
Bounding it in both directions at $\lambda=e^\eps$ by $\delta$ gives $(\eps,\delta)$ differential privacy. Let $s(y)=1/(\sigma\sqrt y)$. Draw a common auxiliary label $Y$ and observe $(Y,U)$, with $U$ conditionally standard normal under $P_Y$ and normal with mean $s(Y)$ and unit variance under $Q_Y$. The tag gives the test extra information. It is a device for comparing distributions and stays hidden in training.

For $b\in\R$, write $\Phi$ and $\phi$ for the standard Gaussian CDF and density, respectively. Define
\begin{equation}\label{eq:h}
 h_b(y)=\Phi(s/2-b/s)-e^b\Phi(-s/2-b/s),
\end{equation}
where $s=s(y)$. Both tagged divergences at $e^b$ equal $\E h_b(Y)$. Indeed, under the shifted alternative the likelihood-ratio test rejects for $U>s/2+b/s$. Integrating and reflecting about $s/2$ yields both directions \citep{analytic,gdp,jl}.

\begin{lemma}[Maximal shift]\label{lem:shift}
The absent and certainly included experiments have both divergences at most $\E h_b(Y)$ for every $b$.
\end{lemma}
\begin{proof}
In noise units the actual shift is
$d=\min(G/C,Y^{-1/2})/\sigma\le s(Y)$.
For the fixed adjacent pair, sample the common contributions conditional on the tag using their common law. Multiply $U$ by $d/s$ and add independent centered Gaussian noise of variance $1-(d/s)^2$. Embed that coordinate along the gradient direction, fill the orthogonal complement with standard Gaussian noise, and restore units, common translations and public scaling. This same transformation produces the two actual laws from the tagged pair. Apply data processing. For $G=0$, the two laws coincide.
\end{proof}
The remaining problem is to bound an entire family of expectations when the spectrum in \eqref{eq:sketch} is unknown. Equality for the tagged experiment can overstate the privacy loss of the released output.

%% file: order.tex
\section{A common worst spectrum}\label{sec:order}
For $w$ in the probability simplex $\Delta_d$, define
\[
 \Psi_b(w)=\E h_b\Big(\sum_i w_iX_i\Big).
\]
Write $u\succeq w$ if the sum of the largest $\ell$ entries of $u$ is at least the corresponding sum for $w$ for every $\ell$. A function that increases weakly in this order is Schur-convex \citep{major}. The most concentrated vector is a vertex $e_1$.

\begin{theorem}[Spectral order]\label{thm:main}
Let $\tau=1/(12\sigma^2)$. For any $d$ and integer $k$ with
\begin{equation}\label{eq:sufficient}
 k>4,\qquad \tau\le 1-4/k,
\end{equation}
$\Psi_b$ is Schur-convex for every real $b$. In particular,
$\max_{w\in\Delta_d}\Psi_b(w)=\E h_b(V_k)$
simultaneously for all $b$. Conversely, if $d\ge3$ and $\Psi_0$ is Schur-convex, then
\begin{equation}\label{eq:necessary}
 \tau\le\frac{k-2+\sqrt{(k-6)^2+24}}{2k}
 =1-\frac4k+\frac6{k^2}+O(k^{-3}).
\end{equation}
\end{theorem}

\begin{figure}[htbp]
\centering
\includegraphics[width=0.59\linewidth]{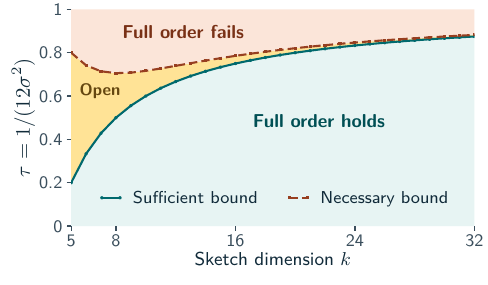}
\caption{Full spectral order in dimension $d\ge3$. The order holds at and below the solid curve and fails strictly above the dashed curve. The band between them remains unresolved. Lines connect integer sketch sizes.}\label{fig:phase}
\end{figure}
The gap in Figure~\ref{fig:phase} is second order in $1/k$. At $k=32$, sufficiency reaches $\tau=0.875$, while \eqref{eq:necessary} rules out full Schur-convexity above approximately $0.8821$. A separate small-noise example in Appendix~\ref{app:reversal} shows that rank one itself can cease to be worst. We first reduce the proof to a scalar curvature inequality and then give the matching obstruction.

\subsection{Why only one threshold matters}
Let $\alpha=k/2$, so $X_i$ has Gamma shape and rate $\alpha$. For $i\ne j$, define the augmented variable
\[
 T=Y+w_iE_i+w_jE_j,
\]
where $E_i,E_j$ are independent exponentials of rate $\alpha$ independent of the $X_i$.

\begin{lemma}[Derivative comparison]\label{lem:der}
For positive weights,
\begin{equation}\label{eq:der}
 (\partial_i-\partial_j)\Psi_b
  =\frac{w_i-w_j}{\alpha}\E h_b''(T).
\end{equation}
For $k>4$, $\E h_0''(T)\ge0$ implies $\E h_b''(T)\ge0$ for every real $b$.
\end{lemma}
\begin{proof}
Extend $\Psi_b$ to positive weights. Differentiation of \eqref{eq:h} gives
$-h_b'(y)=s\phi(s/2-b/s)/(2y)$.
For fixed $b,\sigma$, the first two derivatives are bounded by exponential decay at zero and polynomial decay or faster at infinity. This justifies differentiation inside the expectation. Size biasing $X_i$ increases its shape by one. Consequently
$\partial_i\Psi_b=\E h_b'(Y+w_iE_i)$.
For an exponential $E$ of rate $\alpha$, integration by parts gives
\[
 \E[f(x+cE)-f(x)]=(c/\alpha)\E f'(x+cE).
\]
Adding the missing increment to each derivative and subtracting yields \eqref{eq:der}, a version of the Gamma augmentation argument of \citet{gamma}.

The density $f_T$ is unimodal and absolutely continuous, vanishing at both endpoints. Indeed, the summands with positive coefficients have log-concave densities, and their convolution is log-concave \citep[Theorem~4 and Lemma~5]{gamma}. Let $m$ be a mode. The factor
\[
 L_b(y)=\frac{-h'_b(y)}{-h'_0(y)}
       =\exp\big(b/2-b^2\sigma^2y/2\big)
\]
is nonincreasing. Hence $(L_b(y)-L_b(m))f_T'(y)\ge0$ almost everywhere. Integrating by parts gives
\begin{align*}
 \E h_b''(T)&=\int_0^\infty (-h_0')L_b f_T'\,dy\\
 &\ge L_b(m)\E h_0''(T).
\end{align*}
\end{proof}
The same transfer follows from the single-crossing theorem of \citet[Theorem~3]{yu} for Gamma sums. The unresolved sign is at $b=0$, where the test is total variation.

\subsection{A quantitative bound on mean curvature}
Put $a=1/(8\sigma^2)=3\tau/2$ and $g(y)=y^{-7/2}e^{-a/y}$. Direct differentiation gives
\begin{equation}\label{eq:curvature}
 h_0''(y)=\frac{3g(y)}{4\sigma\sqrt{2\pi}}(y-\tau).
\end{equation}
The kernel is concave for $y<\tau$. The relevant quantity is therefore the mean of $T$ after weighting by $g(T)$. Write $\E_* f(T)=\E[g(T)f(T)]/\E g(T)$.

\begin{lemma}[Tilted mean]\label{lem:tilt}
For every augmented $T$ above, $M_*=\E_*T$ satisfies
\[
 M_*\left(1+\frac{9}{4a\alpha}\right)
 \ge 1-\frac{1}{2\alpha}.
\]
\end{lemma}
\begin{proof}
Write $T=\sum_\ell c_\ell U_\ell$ with independent Gamma variables of rate $\alpha$ and shapes $\nu_\ell\in\{\alpha,1\}$. All coefficients lie in $[0,1]$. Define
$L=\sum_\ell c_\ell^2U_\ell/T\in[0,1]$.
Integrate the derivative of $u^{\nu_\ell}e^{-\alpha u}g(T)$ in $u=U_\ell$ conditional on the remaining variables. Both boundary terms vanish. Multiplying by $c_\ell$ and summing gives
\[
 \E[Tg(T)]=\E T\,\E g(T)+
 \frac{1}{\alpha}\E[TLg'(T)].
\]
Since $tg'(t)/g(t)=a/t-7/2$, we get
\begin{equation}\label{eq:stein}
 M_*=\E T+\alpha^{-1}\E_*[L(a/T-7/2)] .
\end{equation}
Dropping the positive term $a/T$ would lose the leading constant. Instead use the following affine lower bound, valid for all $t>0$ and $\ell\in[0,1]$,
\begin{align*}
 \ell(a/t-7/2)&\ge\min(0,a/t-7/2)\\
 &\ge-1/2-9t/(4a).
\end{align*}
The last step uses $a/t+9t/(4a)\ge3$, with equality at $t=\tau$. Taking tilted expectations in \eqref{eq:stein} and using $\E T=1+(w_i+w_j)/\alpha\ge1$ proves the bound.
\end{proof}

\begin{proof}[Proof of sufficiency in Theorem~\ref{thm:main}]
Lemma~\ref{lem:tilt} gives $M_*\ge\tau$ whenever
$\tau+3/k\le1-1/k$. By \eqref{eq:curvature} and Lemma~\ref{lem:der}, $(w_i-w_j)(\partial_i-\partial_j)\Psi_b\ge0$.
An equalizing transfer between two coordinates therefore cannot increase $\Psi_b$. Symmetry and the characterization of majorization by these transfers give the order in the interior. Bounded convergence extends it to the closed simplex. The vertex majorizes every spectrum.
\end{proof}

\subsection{A converse from two vanishing weights}
\begin{proof}[Proof of necessity in Theorem~\ref{thm:main}]
Restrict to the face containing $(1-3t,2t,t)$ for small $t>0$. Schur-convexity forces the derivative difference for the last two coordinates to be nonnegative. Divide \eqref{eq:der} by $t/\alpha$ and take $t\downarrow0$. Bounded convergence gives $\E h_0''(X)\ge0$ for $X\sim V_k$.

Now use the tilt $g(X)$ and put $m_1=\E_*X^{-1}$, $m_2=\E_*X^{-2}$ and $u=\tau m_1$. The Gamma identity $\E[Xf(X)]=\E f(X)+\alpha^{-1}\E[Xf'(X)]$ for $f=g$ and $f(x)=g(x)/x$ yields
\begin{align*}
 \tau&\le\E_*X=1-7/k+3u/k,\\
 1&=(1-9/k)m_1+3\tau m_2/k.
\end{align*}
As $m_2\ge m_1^2$, these imply
\[
 (k-9)u+3u^2\le k\tau\le k-7+3u.
\]
The quadratic inequality bounds $u$ above by
$(12-k+\sqrt{(k-6)^2+24})/6$.
Substitute into the upper bound on $k\tau$ to obtain \eqref{eq:necessary}.
\end{proof}
This witness compares two nearby spectra on a face with three active coordinates. It does not compare either one to the vertex directly.

%% file: accounting.tex
\section{From spectral order to a training bound}
\label{sec:hpp}
The vertex bound already applies to a plain Gaussian sketch. A low-rank approximation can do better because it removes the directions that could carry most of the spectral mass. We first ask how to exploit a cap on the remaining weights.

\begin{corollary}[Residual cap]\label{cor:cap}
Assume \eqref{eq:sufficient}. Let $H,w_i\ge0$, $H+\sum_iw_i=1$ and $\max_i w_i\le1/r$ for an integer $r\ge1$. Then
\[
 \E h_b\Big(H+\sum_iw_i X_i\Big)\le \E h_b(V_{rk}).
\]
\end{corollary}
\begin{proof}
Replace $H$ by the sum of $m\ge r$ new independent copies of $X_1$ weighted by $H/m$. A vector of $r$ entries $1/r$, padded with zeros, majorizes these combined weights. Apply Theorem~\ref{thm:main} and pass to the limit by the strong law and bounded convergence.
\end{proof}

\subsection{A two-component bound for Gaussian Hutch++}
Draw independent standard Gaussian matrices $S,Z$, each with $k$ columns. Let $Q$ have orthonormal columns spanning the range of $OS$ and set $P=I-QQ^\top$. Gaussian Hutch++ \citep{hpp,rc} uses the normalized estimate
\begin{equation}\label{eq:hpp}
 Y=\underbrace{\tr(Q^\top OQ)}_{H}
       +\tr(Z^\top POPZ)/k.
\end{equation}
Given $S$, the eigenvalues of $POP$ are the residual weights. They sum to $1-H$. The deterministic component $H$ depends on $S$, so we apply Corollary~\ref{cor:cap} conditionally.

\begin{lemma}[Residual eigenvalue]\label{lem:gordon}
Let $m_k=\E\chi_k$ and $G_k(t)=\exp[-(m_k-\sqrt t)_+^2/2]$. For $t\ge1$,
\[
 \Pr(\|POP\|_{\op}>1/t)\le G_k(t).
\]
\end{lemma}
The key observation is geometric. A large surviving eigenvalue forces the kernel of $S^\top$ to meet a fixed subset of the unit sphere of Gaussian width at most $\sqrt t$. Gordon's escape inequality \citep{gordon,foucart} then gives the bound. Appendix~\ref{app:gordon} proves the width estimate.

\begin{theorem}[One comparison for all thresholds]\label{thm:hpp}
Under \eqref{eq:sufficient}, let $r\ge1$ be an integer and $p=G_k(r)$. For the estimator in \eqref{eq:hpp},
\begin{equation}\label{eq:mix}
 \E h_b(Y)\le p\E h_b(V_k)+(1-p)\E h_b(V_{rk})
\end{equation}
for every $b$. The right side is a tagged Gaussian comparison with a branch probability independent of the gradient.
\end{theorem}
\begin{proof}
Conditional on a residual norm at most $1/r$, use Corollary~\ref{cor:cap} with $r$. Otherwise use the same result with $r=1$. The latter bound is larger by Theorem~\ref{thm:main}. Replacing the probability of the second event by its upper bound $p$ thus preserves domination.
\end{proof}

At $k=32$, \eqref{eq:sufficient} permits $\sigma\ge\sqrt{2/21}$. With $r=8$, the comparison draws $V_{32}$ with probability about $0.020724$ and $V_{256}$ otherwise. This probability bounds a spectral event. Both branches incur a privacy cost. One does not add $p$ to the target $\delta$. Appendix~\ref{app:gordon} extends the argument to multiple matrices.

\subsection{Sampling and composition}\label{sec:comp}
For any absent and included pair $P_0,Q_0$, let $R_q=(1-q)P_0+qQ_0$ for $q>0$. This represents hidden Poisson inclusion. Factoring the positive part gives, for $\lambda\ge1$ and $u=1-\lambda(1-q)$,
\begin{align}
 \D{\lambda}{R_q}{P_0}
 &=q\D{1+(\lambda-1)/q}{Q_0}{P_0},\nonumber\\
 \D{\lambda}{P_0}{R_q}
 &=\begin{cases}
 u\D{\lambda q/u}{P_0}{Q_0},&u>0,\\
 0,&u\le0 .
 \end{cases}\label{eq:sample}
\end{align}
For $\lambda<1$ use the identity
$\D{\lambda}{A}{B}=1-\lambda+\lambda\D{1/\lambda}{B}{A}$.
Thus two-sided domination at all thresholds survives sampling \citep{amplify,zhu}.

\begin{corollary}[Transcript bound]\label{cor:comp}
At each step $j$ and every common released history, assume Section~\ref{sec:test} with a fixed dominating tagged pair $P_j,Q_j$ from Theorem~\ref{thm:main} or~\ref{thm:hpp}. With fixed $q_j$, let $A=\bigotimes_j[(1-q_j)P_j+q_jQ_j]$ and $B=\bigotimes_j P_j$. A valid add/remove bound for the adaptive transcript is
\[
 \delta(\eps)\le
 \max\{\D{e^\eps}{A}{B},\D{e^\eps}{B}{A}\}.
\]
\end{corollary}
This follows from dominating-pair composition \citep{zhu}. Appendix~\ref{app:comp} gives the argument and the numerical inversion. The orientation is fixed along the whole transcript. The comparison draws a fresh tag at each step, even when the unknown spectra change with the released history.

\paragraph{Three bounds for one mechanism.}
Let $\mathcal H_b(V)=\E h_b(V)$. Theorem~\ref{thm:main} and monotonicity of $h_b$ order three comparisons,
\begin{align*}
 p\mathcal H_b(V_k)+(1-p)\mathcal H_b(V_{rk})
 &\le\mathcal H_b(V_k)\\
 &\le\mathcal H_b(\min(V_k,1)).
\end{align*}
We call these \emph{mixture}, \emph{rank} and \emph{envelope}, respectively. Rank ignores the residual cap while retaining the entire rank-one law. Envelope uses the truncated reference of \citet[preprint, Proposition~11]{rc}. The gap in the second inequality has a direct interpretation,
\[
 \int_1^\infty (-h_b'(y))\Pr(V_k>y)\,dy>0.
\]
Indeed, on $V_k>1$ the envelope replaces $h_b(V_k)$ by $h_b(1)$. Integrating the derivative between these points and taking expectations gives the expression above. Thus retaining the upper tail strictly improves the one-step tagged test at every finite threshold. Each inequality holds for both directions before sampling, so the ordering persists in Corollary~\ref{cor:comp}. This lets us isolate the two changes in the analysis with a single implementation of clipping.

%% file: experiments.tex
\section{Experiments}\label{sec:exp}
We ask two questions. How much noise can the new comparison remove at fixed privacy targets? Does changing only this noise scale affect a downstream task? The first comparison is deterministic. The second measures variability across training seeds.

\begin{figure}[htbp]
\centering
\includegraphics[width=\textwidth]{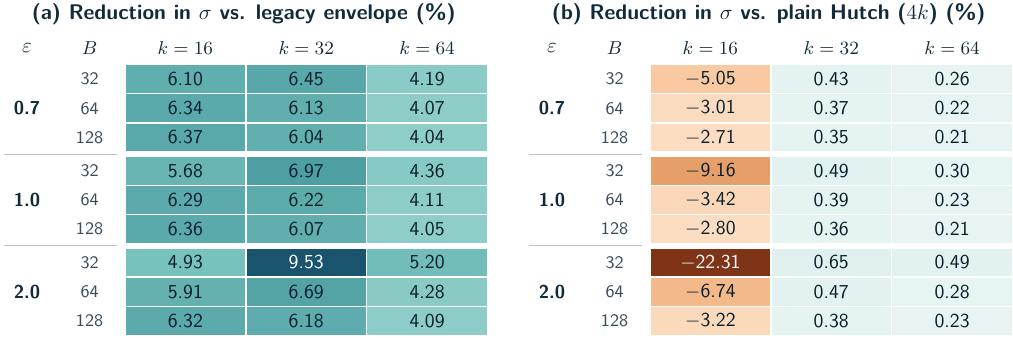}
\caption{Percentage reduction in the calibrated multiplier for the Hutch++ mixture, $100(1-\sigma_{\rm mix}/\sigma_{\rm ref})$, at $q=B/1225$, 200 steps and $\delta=10^{-5}$. Positive values favor the mixture. Left, changing the accountant for the same estimator. Right, changing the estimator to a plain Gaussian sketch with $4k$ probes as the reference. The large reduction on the left can coexist with a loss on the right.}\label{fig:grid}
\end{figure}

\subsection{How much noise does the bound save?}
We fix $\delta=10^{-5}$, 200 steps and $r=8$, crossing $\eps\in\{0.7,1,2\}$, $q\in\{32,64,128\}/1225$ and $k\in\{16,32,64\}$. Changing $q$ also changes expected record accesses. We invert the larger of the two divergences to obtain $\sigma$. We use the same numerical procedure for all five references in Table~\ref{tab:noise}. Exact clipping uses $Y=1$. A plain sketch with $4k$ probes matches the leading number of columns multiplied by $M$ or $M^\top$. Hutch++ uses $k$ each for $MS$, $M^\top(MS)$, $MQ$ and $MZ$. This count excludes QR and projections.

\begin{table}[htbp]
\caption{Noise multipliers at $\eps=0.7$, $q=64/1225$, $k=32$. Only the last three rows use the same clipping mechanism. Their training multipliers round the roots up to the next 0.001.}
\label{tab:noise}
\centering
\small
\begin{tabular}{lrr}
\toprule
Reference & Root $\sigma$ & Training $\sigma$\\
\midrule
Exact clipping & 3.99130 & ---\\
Plain sketch, $4k$ & 4.02646 & ---\\
\midrule
Hutch++ envelope & 4.27335 & 4.274\\
Hutch++ rank & 4.13896 & 4.139\\
Hutch++ mixture & 4.01153 & 4.012\\
\bottomrule
\end{tabular}
\end{table}

\paragraph{Fixed estimator.}
The mixture reduces $\sigma$ relative to the envelope in all 27 cells, by 4.04--9.53\% with median 6.07\% (Figure~\ref{fig:grid}). In Table~\ref{tab:noise}, retaining the upper tail accounts for 51.3\% of the absolute reduction and exploiting residual structure for 48.7\%. These fractions describe the specified sequence of bounds. All tested multipliers also obey $\tau\le1-7/k$, the condition obtained by dropping $a/T$ in \eqref{eq:stein}. The sharper noise condition expands the theorem's scope without affecting this grid.

\paragraph{Different estimator.}
The mixture improves on the plain $4k$ comparator in 18 of 27 cells. Median reductions at $k=16,32,64$ are $-3.42\%$, $0.39\%$ and $0.23\%$, respectively. At $k=16$, the mixture assigns a conservative weight of $0.5403$ to the worse branch and loses in all nine cells. At $k=32$ the reduction in Table~\ref{tab:noise} is only $0.37\%$. These results give little reason to switch estimators on calibration alone.

\paragraph{Numerical checks.}
The 117 distinct roots changed by at most $1.43\times10^{-4}$ across two quadrature resolutions. A separate interval calculation brackets the three Hutch++ roots in Table~\ref{tab:noise} to width $10^{-6}$ (Appendix~\ref{app:num}). The other roots are numerical estimates. The local exact and envelope values differ from $4.073$ and $4.354$ in Table~4 of the preprint of \citet{rc}. The source of this discrepancy remains unresolved. Even the exact-clipping baseline differs, so subtracting our new root directly from the published value would conflate the accounting change with a protocol or numerical difference. All reductions here use our common protocol on both sides.

\subsection{Does the noise reduction affect utility?}
We use BBC News \citep{greene,bbc} and a frozen Qwen2.5-Math-1.5B backbone \citep{qwen}. We train a $96\times96$ update in a fixed subspace of the last MLP down-projection and a $5\times96$ classifier. Stacking their per-record gradients gives a $101\times96$ matrix. The mechanism in every arm uses \eqref{eq:hpp} with $k=32$, $C=1$, $q=64/1225$, a fixed denominator of 64 and 200 SGD steps at learning rate 0.4. The only change is the noise multiplier in Table~\ref{tab:noise}. Appendix~\ref{app:train} details the feature cache, seeds and checks.

\begin{figure}[htbp]
\centering
\includegraphics[width=0.59\linewidth]{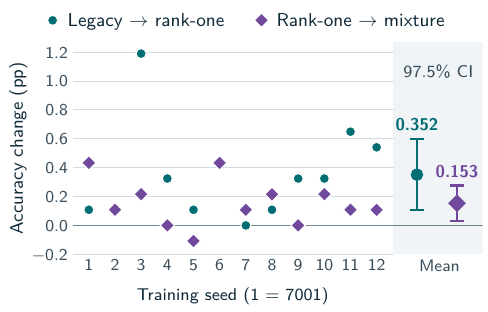}
\caption{Paired accuracy changes on 924 distinct BBC News inputs. Points represent training seeds. The two means have 97.5\% paired Student intervals, giving a Bonferroni family confidence level of at least 95\% under the paired model.}
\label{fig:paired}
\end{figure}

\paragraph{Design.}
We keep all 1,225 training records. We compare the first 192 tokens of each input, excluding 49 test rows seen in training and 27 further duplicates from 1,000 test rows. Within each of twelve seeds the three runs share initialization, sampling masks, sketches and standard normal draws. We compare the final iterates. The envelope and mixture endpoints were specified before training. We added the rank arm after observing the endpoints to study the two successive changes in calibration.

\begin{table}[htbp]
\caption{Mean final performance over twelve seeds on the 924-input split. F1 is macro-averaged and CE is mean cross-entropy in nats. Rows follow decreasing training noise.}
\centering\small
\begin{tabular}{lrrr}
\toprule
Bound & Accuracy (\%) & F1 (\%) & CE\\
\midrule
Envelope & 81.665 & 81.057 & 0.62979\\
Rank & 82.017 & 81.465 & 0.62140\\
Mixture & 82.170 & 81.633 & 0.61358\\
\bottomrule
\end{tabular}
\label{tab:utility}
\end{table}

\paragraph{Results.}
The endpoint difference averages $+0.505$ percentage points (pp), with a paired 95\% Student interval of $[0.261,0.749]$ pp. Eleven seeds improve and one ties. Accuracy on all 1,000 rows increases by 0.500 pp. The other metrics move in the same direction (Table~\ref{tab:utility}).

The post-hoc contrasts in Figure~\ref{fig:paired} average $+0.352$ and $+0.153$ pp, with simultaneous intervals $[0.105,0.599]$ and $[0.031,0.275]$ pp. The second change amounts to 17 net additional correct predictions over twelve runs. Nine seeds improve, two tie and one declines. Both intervals describe training randomness conditional on a fixed dataset, backbone and subspace. They give no estimate of task-to-task variation.

%% file: discussion.tex
\section{Related work}
\paragraph{Accounting for randomized norms.}
DP-SGD uses clipping to bound the influence of individual records \citep{dpsgd}. Exact clipping can avoid some of the cost of materializing per-example gradients \citep{fast}. A different approach estimates norms by random projections. The JL analysis of \citet[Supplement, Lemmas~B.5--B.6 and Theorem~B.7]{jl} already gives a tagged Gaussian comparison at scale $V_k$ for a projected vector. In the matrix setting a probe acts along one axis, so the law varies with the singular values. \citet{rc} study this dependence using convex order and distribution envelopes. We recover the same $V_k$ comparison for unknown matrix spectra in a specified regime and refine it for a randomized low-rank head. The noise threshold and the residual cap address different parts of this extension.

\paragraph{Spectral inequalities.}
Gamma convolution identities and tail comparisons \citep{gamma,yu,hallman} explain why no single CDF need be maximal everywhere. Single crossing allows transfer across thresholds once the sign of the integrated difference is known. The quantitative step here is to establish this sign for a kernel with changing curvature and to derive a converse. In a different application of majorization to privacy, \citet{plrvo,lap2} study coordinatewise moments for Laplace noise. Our variables are squared singular values, and our objective is the Gaussian test after averaging over norm estimates.

\paragraph{Composition.}
We rely on known sampling and dominating-pair results \citep{amplify,zhu}. Privacy-loss convolution and characteristic functions already support numerical composition \citep{fft,prv,zhu}. Our analysis changes which one-step law enters that calculation.

\section{Limitations and conclusion}
Theorem~\ref{thm:main} characterizes the boundary for the full spectral order to first order. The exact transition inside the remaining band and the threshold for vertex maximality alone are open. Our comparison exposes a hypothetical tag and takes a maximal shift, both of which can be conservative. The Hutch++ bound additionally charges for a worst-case residual event. Its utility evidence comes from one small fine-tuning task with cached features. We did not measure the efficacy or runtime of replacing Hutch++ by another estimator.

For practitioners already using Gaussian sketches, the result gives a way to calibrate noise without changing how gradients are clipped. The main mathematical point is that the sign of a tilted mean can resolve a privacy comparison even when pointwise convexity fails.

\section*{Impact Statement}
More precise accounting can reduce the utility cost of protecting training records. Applying these bounds with correlated sampling, exposed sketches or an incompatible noise generator could leave those records less protected than claimed. Implementers should verify the conditional laws, numerical errors and release interface separately. The public-data study shares randomness for comparison. A privacy guarantee for one idealized run does not justify joint release of these training artifacts.

\section*{AI Disclosure Statement}
OpenAI Codex assisted with literature review, problem formulation, mathematical derivations and proof checks, experimental design, implementation, execution, analysis, figures and manuscript drafting. Checks included direct derivations of the inequalities, numerical comparisons between integration methods, an independent interval implementation and replay of saved predictions. These checks also used AI assistance. The task uses existing class labels and deterministic evaluation code. No language model judged the predictions.

%% file: proofs.tex
\section{Where the order fails}\label{app:reversal}
The necessity argument in Theorem~\ref{thm:main} constrains the full order. The following example addresses the weaker question of whether a vertex always dominates.

\begin{proposition}
For any fixed positive integer $k$, at $b=0$ the spectrum $(1/2,1/2)$ yields a strictly larger test than $(1,0)$ for all sufficiently small $\sigma>0$.
\end{proposition}
\begin{proof}
Define $A_\nu=1-\E h_0(V_\nu)=2\E\bar\Phi(1/(2\sigma\sqrt{V_\nu}))$ with $\bar\Phi=1-\Phi$. We claim
\[
 \lim_{\sigma\downarrow0}\sigma\log A_\nu
 =-\inf_{t>0}\left(\frac{\nu t}{2}+\frac1{8t}\right)
 =-\frac{\sqrt\nu}{2}.
\]
Set $m=\nu/2$ and $t=\sigma y$ in the Gamma density. Up to a constant times $\sigma^{-m}$ the integral has integrand $t^{m-1}e^{-mt/\sigma}\bar\Phi(1/(2\sqrt{\sigma t}))$. The Gaussian upper bound gives an exponential factor $e^{-1/(8\sigma t)}$. Reserve a factor $e^{-\eta mt/\sigma}$ to integrate the polynomial for fixed $0<\eta<1$. Bound the remaining exponential by its maximum with rate at least $(1-\eta)\inf_{t>0}(mt+1/(8t))$, then send $\eta$ to zero. For a lower bound take a compact interval around the minimizer. There, integrating the Gaussian density from $x$ to $x+1/x$ at $x=1/(2\sqrt{\sigma t})$ gives a lower bound by a constant times $\sqrt{\sigma}\,e^{-1/(8\sigma t)}$ uniformly for small $\sigma$. Shrink the interval to its center. The polynomial factors vanish on the scaled log scale. Thus $A_{2k}/A_k\to0$. The two spectra have scale laws $V_{2k}$ and $V_k$, respectively, giving the claim.
\end{proof}

\section{Residual control and multiple matrices}\label{app:gordon}
\begin{proof}[Proof of Lemma~\ref{lem:gordon}]
Put $a=1/t$. On the event of interest take a unit eigenvector $u$ for the top eigenvalue of $POP$. Then $Pu=u$, $S^\top Ou=0$ and $u^\top Ou>a$. The vector $u$ lies in the range of $O$ since $P$ preserves that range. In an orthonormal basis of its positive eigenspace with eigenvalues $\lambda_i$, the vector $z=Ou/\|Ou\|$ belongs to the deterministic set
\[
 K=\left\{z:\|z\|_2=1,\quad \sum_i\frac{a-\lambda_i}{\lambda_i^2}z_i^2\le0\right\}.
\]
If $K$ is empty the event is impossible. Otherwise put $D_i=1-a/\lambda_i+a^2/\lambda_i^2>0$. For $z\in K$ we have $\sum_iD_i z_i^2\le1$, and $D_i^{-1}\le\lambda_i/a$ by $(\lambda_i-a)^2\ge0$. For a standard Gaussian vector $g$, weighted Cauchy--Schwarz and Jensen's inequality give
\[
 \E\sup_{z\in K}|\langle g,z\rangle|
 \le\E\sqrt{\sum_i g_i^2/D_i}\le\sqrt{\sum_i\lambda_i/a}=\sqrt t.
\]
The restriction of $S^\top$ to this fixed eigenspace is a standard Gaussian matrix. Gordon's comparison \citep{gordon,foucart} gives $\E F(S)\ge m_k-\sqrt t$ for $F(S)=\inf_{z\in K}\|S^\top z\|_2$ and $m_k=\sqrt2\,\Gamma((k+1)/2)/\Gamma(k/2)$. The function $F$ is 1-Lipschitz in Frobenius norm by the reverse triangle inequality. A kernel intersection forces $F=0$. When $m_k>\sqrt t$, the Gaussian lower tail bound gives $G_k(t)$. Otherwise 1 suffices.
\end{proof}

If orthogonalization extends a deficient basis by extra orthonormal columns before drawing residual probes, the new orthogonal complement is smaller. The largest residual eigenvalue cannot increase, by the variational characterization. The trace decomposition still applies. This reasoning concerns exact orthogonal projections.

\begin{corollary}[Weighted layers]
Consider a fixed weighted sum of normalized estimates \eqref{eq:hpp} with weights $v_\ell\ge0$ summing to one, specified before the heads are drawn. Assume each head has the Gaussian marginal in Lemma~\ref{lem:gordon}, and the residual matrices are independent standard Gaussian conditional on all heads. If $m_k\ge\max(3,\sqrt r+2/\sqrt r)$, then \eqref{eq:mix} holds with the same $p$ under \eqref{eq:sufficient}.
\end{corollary}
\begin{proof}
Condition on all heads. Concatenate the spectra of the residuals scaled by $v_\ell$. A cap violation has probability at most $\sum_{\ell:rv_\ell>1}G_k(rv_\ell)$ by a union bound, since each unweighted eigenvalue is at most one. On $[1,r]$ the ratio $G_k(t)/t$ is nondecreasing if $\sqrt t(m_k-\sqrt t)\ge2$. Concavity in $\sqrt t$ reduces this to the two endpoints, as assumed. Thus the sum is at most $\sum_\ell v_\ell G_k(r)=G_k(r)$. Apply the conditional argument of Theorem~\ref{thm:hpp}.
\end{proof}

\section{Adaptive composition and inversion}\label{app:comp}
\begin{proof}[Proof of Corollary~\ref{cor:comp}]
Fix the orientation. Let $a(h)$ and $d(h)$ be densities of the two past laws relative to their sum $\mu$, and write $K_h,L_h$ for the next conditional laws. The divergence of past and present together is
\[
 \int_{\{a>0\}}a(h)D_{\lambda d(h)/a(h)}(K_h\Vert L_h)\,d\mu(h),
\]
where $D_0=1$. By \eqref{eq:sample} and the common-history assumption we may upper bound each conditional divergence by that of a single fixed sampled pair. This gives the divergence of the original past tensored with the comparison step. Integrating first over this step permits induction on the past at every threshold. Repeating with the opposite orientation proves the claim \citep[Theorems~10--11]{zhu}.
\end{proof}

Under the absent tagged law write $u=sZ-s^2/2$ with $Z\sim\N(0,1)$, $R=1-q+qe^u$ and $L=\log R$. At step $j$ define $\varphi_j(t)=\E_{P_j}\exp((1/2+it)L_j)$. With the upper sign for $A$ against $B$ and the lower sign for the reverse experiment, the product divergences are
\begin{equation}\label{eq:fourier}
 \delta_{\pm}=1-\frac{e^{\eps/2}}{\pi}\int_0^\infty
 \frac{\operatorname{Re}\{e^{\mp it\eps}\prod_j\varphi_j(t)\}}{1/4+t^2}\,dt .
\end{equation}
Indeed, with $X=\sum_j L_j$, $1-\delta_+=\E_B\min(e^X,e^\eps)$. Factor out $e^{(X+\eps)/2}$ and Fourier-invert $e^{-|X-\eps|/2}$. The reverse direction uses $e^{-|X+\eps|/2}$. Absolute integrability follows from $\E e^{X/2}\le1$. Increasing $\sigma$ attenuates each Gaussian coordinate by the ratio of the old to new noise multiplier, followed by a variance-restoring independent Gaussian perturbation. This common postprocessing makes both divergences nonincreasing. Gaussian continuity in total variation at each fixed tag and bounded convergence imply continuity in $\sigma>0$.

%% file: numerics.tex
\section{Numerical accounting}\label{app:num}
\subsection{Grid and independent checks}
We solve $\max(\delta_+,\delta_-)=10^{-5}$ by Brent's method using \eqref{eq:fourier}. The first pass uses 36 nodes for each Gamma scale, 48 for the standard Gaussian, and 18 per frequency panel on a partition with endpoints $0,0.5,1,3,8,16,32,56,84$. The second uses 64, 88 and 30 nodes, extending the partition by $112,144$. Scale quadrature uses generalized Gauss--Laguerre on the positive half line or Gauss--Legendre on $(0,1)$ plus the exact atom for the envelope. Gaussian and frequency quadrature use Gauss--Hermite and Gauss--Legendre, respectively. We omit tilted weights below $10^{-25}$ on this floating-point grid. The root tolerance is $3\times10^{-9}$ in $\sigma$. All 117 solutions passed the two-resolution check, including nine shared exact-clipping roots and four roots for each of the 27 cells. As a separate consistency check, linear FFT convolution at $(\eps,B,k)=(2,32,16)$ agreed within $1.38\times10^{-5}$ in multiplier for exact, envelope, rank and mixture. Agreement across discretizations does not bound their common error.

\subsection{Independent enclosures at the training setting}
\label{app:interval}
For the three Hutch++ comparisons we also evaluated the two endpoints of each bracket and the training value in Table~\ref{tab:intervals}. This calculation fixes $q=64/1225$, $\eps=0.7$, $\delta=10^{-5}$, $k=32$, $r=8$ and $n=200$ steps. It uses 192-bit ball arithmetic in \texttt{python-flint} 0.8.0. The following error analysis applies only at these nine points, all in $4\le\sigma<4.3$.

\begin{table}[htbp]
\centering\small
\caption{Enclosures for the ideal comparison at the training setting. At each left endpoint the larger divergence exceeds $10^{-5}$, and at each right endpoint both are below $10^{-5}$. The final two columns enclose the divergences at the rounded training value in units of $10^{-6}$.}
\label{tab:intervals}
\begin{tabular}{lcrcc}
\toprule
Bound & Root bracket & Used & $10^6\delta_+$ & $10^6\delta_-$\\
\midrule
Envelope & $[4.273347,4.273348]$ & 4.274 & $[9.9752967,9.9752969]$ & $[3.2522320,3.2522322]$\\
Rank & $[4.138964,4.138965]$ & 4.139 & $[9.9986015,9.9986017]$ & $[3.1285365,3.1285367]$\\
Mixture & $[4.011529,4.011530]$ & 4.012 & $[9.9810169,9.9810171]$ & $[3.3702181,3.3702183]$\\
\bottomrule
\end{tabular}
\end{table}

\paragraph{Eliminating the scale variable.}
For $Y=V_{2m}$, the density of $u=sZ-s^2/2$ after marginalizing $Y$ is
\[
 f_m(u)=\frac{\sigma e^{-u/2}m^m}{\sqrt{2\pi}\Gamma(m)}I_m,\quad
 I_j=\int_0^d y^{j-1/2}\exp(-Ay-B/y)\,dy,\quad
 A=m+\sigma^2u^2/2,\quad B=1/(8\sigma^2),
\]
where $d=\infty$. For $Y=\min(V_{2m},1)$, take $d=1$ and add the conditional density at $Y=1$ weighted by $e^{-m}\sum_{j=0}^{m-1}m^j/j!$. The mixture uses a weighted sum of the marginal densities for $m=16,128$. Differentiating in $d$ verifies the initial conditions below, and integration by parts gives the recurrence,
\begin{align*}
 F_\pm&=e^{\pm2\sqrt{AB}}\operatorname{erfc}(\sqrt{B/d}\pm\sqrt{Ad}),\\
 I_{-1}&=\sqrt{\pi}(F_-+F_+)/(2\sqrt B),\qquad I_0=\sqrt{\pi}(F_--F_+)/(2\sqrt A),\\
 AI_{j+1}&=(j+1/2)I_j+BI_{j-1}-d^{j+1/2}e^{-Ad-B/d}.
\end{align*}
For the infinite endpoint take limits. These formulas evaluate the integrand on the real axis without a scale grid.

\paragraph{Periodization.}
Let $h=1/12$ and periodize $e^{-|x|/2}$ with period $2\pi/h$. The Fourier series yields weights $h/(\pi(1/4+j^2h^2))$ at nonnegative frequencies $jh$, with half weight at zero. In the expectation of $e^{(X+\eps)/2}e^{-|X\mp\eps|/2}$, use $e^{-|z|/2}\le e^{\pm z/2}$ with the decaying sign for each nonzero translate. Since $\E_B e^X=1$, summing both geometric series gives an aliasing error at most $2e^\eps/(\exp(\pi/h)-1)<1.71\times10^{-16}$.

\paragraph{Real-axis tails.}
For either Gamma shape, $\Pr(Y<0.04)\le b_0=\max_{m\in\{16,128\}}(0.04m)^m/m!<3.79\times10^{-17}$ by dropping the decreasing exponential in the density. Conditional on $Y$, $\E\sqrt R\le1$. On $Y\ge0.04$ we have $s\le1.25$. The inequality $\sqrt R\le(1+R)/2$ reduces the tilted tail to a mixture of normals with means $\pm s^2/2$ and variance $s^2$. The additional contribution from $|u|>14$ is at most $2\exp[-(14-1.25^2/2)^2/(2\cdot1.25^2)]<1.05\times10^{-24}$.

\paragraph{Spatial quadrature.}
For $|t|\le160$ integrate $f(u)R(u)^{1/2+it}$ on 28 unit panels of $[-14,14]$ with 96-point Gauss--Legendre quadrature. The Bernstein ellipse with parameter 2 on each panel has $|\Im u|\le0.375$, $|\Re u|\le14.125$. The real part of $R$ is positive and $|\arg R|\le0.375$. The conditional Gaussian density at complex $u$ is bounded in modulus by $\sigma\sqrt{Y}\exp(cY/2)/\sqrt{2\pi}$, $c=4.3^2(0.375)^2$. Cauchy--Schwarz, $\E Y\le1$ and the Gamma moment generating function bound the marginal density by $4.3(1-c/16)^{-8}/\sqrt{2\pi}$, also ensuring analyticity by domination. The looser bound $20000$ suffices. With $M=20000e^{7.0625+60}$ for the integrand, the degree-$j$ Chebyshev coefficient has modulus at most $2M2^{-j}$ by the contour formula. Exactness through degree 191 and positivity bound the total quadrature error by $28\cdot8M2^{-192}<9.52\times10^{-23}$.

\paragraph{Frequency tail.}
For $Y\ge0.04$, the tilted density in $\log R$ is $\phi((u+s^2/2)/s)R^{3/2}e^{-u}/(sq)$. Its log, viewed as a function of $u$, has second derivative at most $-1/s^2+3/8<0$. Its total variation is twice its maximum. Using $(x+y)^{3/2}\le\sqrt2(x^{3/2}+y^{3/2})$ and completing the two squares bounds that variation by
\[
 \frac{2}{s q\sqrt\pi}\left((1-q)^{3/2}e^{s^2}+q^{3/2}e^{-s^2/8}\right)
 \le\frac{2}{q\sqrt\pi}\left(\frac{1+q^{3/2}}{s}+3s\right),
\]
since $e^{s^2}\le1+3s^2$ here. The last bound increases with $Y$ above one, so the uncapped variable also upper bounds the capped case there. Use $\E\sqrt{V_{2m}}\le1$ and $\E V_{2m}^{-1/2}\le\sqrt{16/15}$. Averaging the bound gives at most 110.71. Integration by parts thus yields $|\varphi(t)|\le b_0+116/|t|$ for nonzero $t$. The sum of frequency weights times $e^{\eps/2}$ is below 3 by integral comparison. The omitted terms $j>1920$ cost at most $3(b_0+116/160)^{200}<3.51\times10^{-28}$.

\paragraph{Propagation.}
Let $e$ be the sum of the single-step real-axis tail and quadrature bounds. Since $|\varphi|\le1$, the error in the retained series is at most $3ne(1+e)^{n-1}<2.28\times10^{-14}$. Adding both frequency errors keeps the external budget below $2.30\times10^{-14}$. We widen every ball by $3\times10^{-14}$, in addition to its arithmetic radius below $10^{-18}$. Table~\ref{tab:intervals} rounds outwards. This argument relies on correct ball operations and encloses the mathematical comparison only.

%% file: replication.tex
\section{All calibration settings}\label{app:grid}
Table~\ref{tab:all} gives all cells of Figure~\ref{fig:grid}. The sketch dimension refers to each of the two $k$-column Hutch++ matrices. Plain uses a single $4k$-column Gaussian matrix. The rank law also applies to a plain $k$-column sketch. Percentage changes use unrounded roots.

\begin{table}[htbp]
\caption{Noise grid for $q=B/1225$, $\delta=10^{-5}$, 200 steps and $r=8$. The last two columns give $100(1-\sigma_{\rm mix}/\sigma_{\rm ref})$. Negative values favor the comparator.}
\centering\small
\label{tab:all}
\begin{tabular}{rrr rrrr rr}
\toprule
$k$ & $\eps$ & $B$ & Envelope & Rank & Mixture & Plain & vs.\ envelope (\%) & vs.\ plain (\%)\\
\midrule
16 & 0.7 & 32 & 2.4493 & 2.3848 & 2.3000 & 2.1894 & 6.10 & -5.05 \\
16 & 0.7 & 64 & 4.4684 & 4.3103 & 4.1852 & 4.0627 & 6.34 & -3.01 \\
16 & 0.7 & 128 & 8.6688 & 8.3445 & 8.1166 & 7.9024 & 6.37 & -2.71 \\
16 & 1.0 & 32 & 1.9610 & 1.9303 & 1.8497 & 1.6945 & 5.68 & -9.16 \\
16 & 1.0 & 64 & 3.3209 & 3.2111 & 3.1120 & 3.0090 & 6.29 & -3.42 \\
16 & 1.0 & 128 & 6.3223 & 6.0898 & 5.9202 & 5.7588 & 6.36 & -2.80 \\
16 & 2.0 & 32 & 1.4736 & 1.4685 & 1.4009 & 1.1454 & 4.93 & -22.31 \\
16 & 2.0 & 64 & 2.0081 & 1.9655 & 1.8894 & 1.7701 & 5.91 & -6.74 \\
16 & 2.0 & 128 & 3.5094 & 3.3897 & 3.2877 & 3.1851 & 6.32 & -3.22 \\
\midrule
32 & 0.7 & 32 & 2.3056 & 2.2406 & 2.1568 & 2.1661 & 6.45 & +0.43 \\
32 & 0.7 & 64 & 4.2733 & 4.1390 & 4.0115 & 4.0265 & 6.13 & +0.37 \\
32 & 0.7 & 128 & 8.3105 & 8.0410 & 7.8084 & 7.8359 & 6.04 & +0.35 \\
32 & 1.0 & 32 & 1.7893 & 1.7461 & 1.6645 & 1.6726 & 6.97 & +0.49 \\
32 & 1.0 & 64 & 3.1658 & 3.0694 & 2.9690 & 2.9806 & 6.22 & +0.39 \\
32 & 1.0 & 128 & 6.0565 & 5.8621 & 5.6889 & 5.7093 & 6.07 & +0.36 \\
32 & 2.0 & 32 & 1.2293 & 1.2150 & 1.1121 & 1.1194 & 9.53 & +0.65 \\
32 & 2.0 & 64 & 1.8659 & 1.8172 & 1.7410 & 1.7491 & 6.69 & +0.47 \\
32 & 2.0 & 128 & 3.3507 & 3.2473 & 3.1436 & 3.1557 & 6.18 & +0.38 \\
\midrule
64 & 0.7 & 32 & 2.2434 & 2.1894 & 2.1493 & 2.1548 & 4.19 & +0.26 \\
64 & 0.7 & 64 & 4.1697 & 4.0627 & 4.0000 & 4.0087 & 4.07 & +0.22 \\
64 & 0.7 & 128 & 8.1148 & 7.9024 & 7.7872 & 7.8033 & 4.04 & +0.21 \\
64 & 1.0 & 32 & 1.7329 & 1.6945 & 1.6574 & 1.6624 & 4.36 & +0.30 \\
64 & 1.0 & 64 & 3.0867 & 3.0090 & 2.9599 & 2.9667 & 4.11 & +0.23 \\
64 & 1.0 & 128 & 5.9125 & 5.7588 & 5.6732 & 5.6851 & 4.05 & +0.21 \\
64 & 2.0 & 32 & 1.1631 & 1.1454 & 1.1026 & 1.1080 & 5.20 & +0.49 \\
64 & 2.0 & 64 & 1.8118 & 1.7701 & 1.7343 & 1.7392 & 4.28 & +0.28 \\
64 & 2.0 & 128 & 3.2680 & 3.1851 & 3.1342 & 3.1413 & 4.09 & +0.23 \\
\bottomrule
\end{tabular}
\end{table}

\section{Utility experiment and reproducibility}\label{app:train}
\paragraph{Data and features.}
We used the following data and model snapshots.
\begin{center}
\begin{tabular}{ll}
\texttt{SetFit/bbc-news} & \texttt{9c31f7087a8c225be8b4c420d70216ef1f121eb0}\\
\texttt{Qwen/Qwen2.5-Math-1.5B} & \texttt{4a83ca6e4526a4f2da3aa259ec36c259f66b2ab2}
\end{tabular}
\end{center} Tokenization adds no special tokens. A mask excludes right padding. The 192-token limit truncates 2,195 of 2,225 rows. We compare the resulting token sequences exactly. The 1,225 training rows have 1,190 distinct inputs. Removing training overlaps and retaining the first occurrence of each remaining test sequence gives 924 evaluation inputs. The task is five-way classification.

\paragraph{Trainable parameters.}
Draw Gaussian matrices on the CPU using PyTorch seed 20261215 and take thin QR in double precision for $U\in\R^{1536\times96}$ and then $V\in\R^{8960\times96}$. Cast the bases to single precision. The final MLP down-projection is perturbed by $\eta UDV^\top$ where $D\in\R^{96\times96}$ starts at zero. Let $x$ be the input of this projection and $h$ the original final residual stream before the last normalization. With row vectors, the representation for a valid token is
\[
 z=\frac{hU+\eta(xV)D^\top}{\sqrt{\max(10^{-10},\operatorname{mean}((hU)^2))}}.
\]
The denominator averages coordinates of the original projection. The public calibration text was \emph{The quick brown fox jumps over the lazy dog. Reading a book can be an enjoyable way to spend a quiet afternoon.} We fixed $\eta=\operatorname{RMS}(hU)/\operatorname{RMS}(xV)=7.22131252$ over its valid positions and features. We replace the final normalization and vocabulary head. We average $\tanh(z)$ over valid positions, normalize the result to unit $\ell_2$ norm with a $10^{-8}$ floor, then apply a learned $5\times96$ classifier. Its entries start as independent centered Gaussian draws with standard deviation 0.03. In total, 9,696 coordinates are trainable.

\paragraph{Optimization.}
Stack the per-record cross-entropy gradients of $D$ and the classifier into $M$. For each sampled record draw independent $S,Z\in\R^{96\times32}$. The implementation uses reduced QR of $M^\top(MS)$ for $Q$ and computes
\[
 \widehat G=\sqrt{\max(10^{-30},\|MQ\|_F^2+\|MZ-MQ(Q^\top Z)\|_F^2/32)} .
\]
Clip the concatenated gradient once. Add independent Gaussian noise on every coordinate of the sum, including for an empty batch, then divide by 64. Use SGD without momentum or decay. Seeds 7001--7012 use offsets $10^5,2\cdot10^5,3\cdot10^5,4\cdot10^5$ for CPU masks, GPU sketches, GPU noise and GPU classifier initialization, respectively. All three arms reuse each seed's draws. Their gradients evolve separately. Each seed stays on one device. The initial two arms alternate execution order on each device. The intermediate arm was run later. There was no hyperparameter sweep or checkpoint selection using test data.

\begin{table}[htbp]
\caption{Final correct counts out of 924. Gain and loss count wrong-to-correct and correct-to-wrong changes between adjacent columns for the same seed. The sampling unit for inference is one paired training seed.}
\label{tab:seeds}
\centering\small
\begin{tabular}{rrrrrrrrr}
\toprule
&&\multicolumn{3}{c}{Correct predictions}&\multicolumn{2}{c}{Envelope to rank}&\multicolumn{2}{c}{Rank to mixture}\\
\cmidrule(lr){3-5}\cmidrule(lr){6-7}\cmidrule(lr){8-9}
Seed & GPU & Envelope & Rank & Mixture & Gain & Loss & Gain & Loss\\
\midrule
7001 & 0 & 744 & 745 & 749 & 1 & 0 & 4 & 0 \\
7002 & 1 & 764 & 765 & 766 & 1 & 0 & 1 & 0 \\
7003 & 0 & 687 & 698 & 700 & 11 & 0 & 2 & 0 \\
7004 & 1 & 760 & 763 & 763 & 3 & 0 & 0 & 0 \\
7005 & 0 & 757 & 758 & 757 & 1 & 0 & 1 & 2 \\
7006 & 1 & 740 & 744 & 748 & 4 & 0 & 4 & 0 \\
7007 & 0 & 779 & 779 & 780 & 0 & 0 & 2 & 1 \\
7008 & 1 & 763 & 764 & 766 & 1 & 0 & 2 & 0 \\
7009 & 0 & 790 & 793 & 793 & 3 & 0 & 0 & 0 \\
7010 & 1 & 756 & 759 & 761 & 4 & 1 & 2 & 0 \\
7011 & 0 & 769 & 775 & 776 & 6 & 0 & 1 & 0 \\
7012 & 1 & 746 & 751 & 752 & 5 & 0 & 1 & 0 \\
\bottomrule
\end{tabular}
\end{table}

\paragraph{Inference.}
For each contrast, let $d_i$ be the within-seed accuracy change in percentage points. We report $\bar d\pm t_{11,1-\alpha/2}s_d/\sqrt{12}$ with sample standard deviation $s_d$, using $\alpha=0.05$ for the initial comparison and $0.025$ for each subsequent contrast. These intervals assume independent, approximately normally distributed seed differences. Under independent sign symmetry, enumerating all $2^{12}$ sign assignments and comparing the absolute mean gives $p=0.000977$ for the endpoints. Holm adjustment within the two post-hoc contrasts gives $p=0.001953$ and $0.011719$. These checks do not remove the exploratory nature of the intermediate arm. The corresponding differences on all test rows are $0.350$ and $0.150$ pp.

\paragraph{Computation and checks.}
Two NVIDIA A100 PCIe 40\,GB GPUs ran separate seeds with PyTorch 2.6.0 and CUDA 12.4. The frozen backbone used BF16 and the cached features and optimization used FP32 with TF32 disabled. Across 36 runs we recorded 7,200 updates and 462,294 sampled record occurrences. Summed device-worker timers were 34.9 seconds for feature extraction and 156.5 seconds for cached training runs, about 0.053 GPU-hours combined. These partial timers exclude queueing and external setup. Two checks of the cached projection against a materialized update gave relative errors below $4\times10^{-7}$. First-step checks compared the summed per-record gradients to ordinary batch differentiation and the implicit residual to an explicit projector. A CPU replay of all 12,000 intermediate-arm test predictions found no class disagreements. Across the two original arms the residual term averaged about 0.015\% of the estimated squared norm. The trained gradients in this workload leave little mass outside the captured subspace. The comparison protects against more adverse spectra. The implementation materializes per-record gradients for this study. Its timings do not measure a streaming clipping system.